\documentclass{article}

\PassOptionsToPackage{numbers, compress}{natbib}
\usepackage[preprint]{neurips_2026}

\usepackage[utf8]{inputenc}
\usepackage[T1]{fontenc}
\usepackage{hyperref}
\usepackage{url}
\usepackage{booktabs}
\usepackage{amsfonts}
\usepackage{nicefrac}
\usepackage{microtype}
\usepackage{xcolor}
\usepackage{fontawesome5}

\usepackage{graphicx}
\usepackage{amssymb}
\usepackage{amsmath}

\usepackage{comment}

\title{Fact-Checking Evaluation Must be Ambiguity-Aware}

\author{%
  \textbf{Sukanya Krishna}$^{*1}$ \qquad
  \textbf{Dorsaf Sallami}$^{*3,5}$ \qquad
  \textbf{Maimuna S. Majumder}$^{4}$ \\
  \textbf{Finale Doshi-Velez}$^{1}$ \qquad
  \textbf{Jean-Fran\c{c}ois Godbout}$^{3,5}$ \qquad
  \textbf{Reihaneh Rabbany}$^{2,5}$ \\[6pt]
  \normalfont $^{1}$Harvard University \quad
  $^{2}$McGill University \quad
  $^{3}$Universit\'e de Montr\'eal \\
  \normalfont $^{4}$Harvard Medical School \quad
  $^{5}$Mila \\
  \normalfont \texttt{sukanyakrishna@g.harvard.edu} \quad \texttt{dorsaf.sallami@umontreal.ca} \\
  \normalfont $^{*}$Equal contribution
}

\begin{document}

\maketitle

\begin{abstract}
Current fact-checking benchmarks evaluate systems as if every claim has a single correct label, even when the claim is vague, underspecified, or supported by conflicting evidence. Our position is that this practice is not merely incomplete but actively misleading. It rewards systems for matching benchmark labels while ignoring whether the verification task was well-posed in the first place. We argue that ambiguity must be evaluated explicitly, not hidden inside accuracy and F1 score. To support this position, we introduce an ambiguity-aware evaluation framework\footnote{Source code: \url{https://github.com/ComplexData-MILA/ambiguity-aware-factchecking}} and pilot experiments that first measure how well-posed the claim-evidence pair is and then evaluate whether the model responds appropriately, with a clear verdict when warranted and with uncertainty, abstention, or clarification when the input is ambiguous. This evaluation is intended as a targeted proof of concept supporting our argument, rather than as comprehensive experimental validation.
\end{abstract}

\section{Introduction}
Automated fact-checking is no longer optional. Human and generative systems now produce claims at a scale and speed that manual verification cannot match, while increasingly capable models make misleading or unverified content easier to generate and harder to detect \cite{chen2024combating}. As a result, automated fact-checking systems are becoming a critical component of information ecosystems.%

Evaluating automated fact-checking systems is not merely a technical problem; it shapes how the field understands progress, allocates attention, and ultimately deploys systems in high-stakes settings. Yet much of current evaluation practice presupposes a simplified account of fact-checking, in which each claim is treated as having a
stable verdict against which model outputs can be scored. This assumption obscures how benchmark ``facts'' and verdicts are themselves produced. Dataset creators choose claims, interpret evidence, and reduce \textit{complex judgments} to labels. At each stage, ambiguity can enter the dataset. Claims may be vague or underspecified, evidence may be incomplete or conflicting, and reasonable annotators may disagree about the appropriate verdict \cite{aimeur2025too}. As a result, a benchmark label may reflect one particular interpretation of the task rather than an unambiguous ground truth.
This assumption makes evaluation convenient, but it is often misleading. In realistic fact-checking settings, ambiguity is not an edge case---it is a fundamental property of the task.

Automated claim verification is typically framed as predicting a veracity label for a statement given evidence, while open-domain fact-checking additionally requires retrieving that evidence \cite{survey_claim_verification}. In practice, however, these pipelines are often evaluated end-to-end using aggregate metrics such as accuracy or F1 scores, collapsing multiple stages, claim interpretation, retrieval, reasoning, and explanation, into a single score. This simplification obscures where and why systems fail.

Models can exploit dataset artifacts without using evidence \cite{debiasing_fact_verif}, performance degrades under realistic distribution shifts \cite{sci_fact}, and retrieval does not prevent unsupported or contradictory outputs \cite{ragtruth}. At the same time, efforts to improve factuality evaluation, such as attribution-based metrics or QA-based consistency scoring, remain limited in their ability to capture ambiguity in real-world verification settings \cite{measuring_attribution, qafacteval, attribution_bench}. These issues point to a deeper problem: evaluation assumes that correctness is well-defined, even when the task itself is not.

\textbf{We take the position that automated fact-checking systems should not be evaluated as if all benchmark claims were equally well-posed. Evaluation should first assess ambiguity intrinsic to the claim-evidence pair and then judge model behavior relative to that input quality.} Under this approach, disagreement with a benchmark label is not always a model failure, and appropriate uncertainty in underspecified claims should not be treated as ordinary factual error. Our claim is not merely that ambiguity exists, but that evaluation must represent it explicitly rather than absorb it into aggregate scores.

A simple example illustrates why this distinction matters. Consider the claim: \textit{``South Korea has a highly educated workforce.''} As written, the claim lacks an operational definition of \textit{highly educated}. Under a lenient interpretation, the claim may be judged \texttt{SUPPORTED} if South Korea is compared to the global average on tertiary attainment or schooling. Under a stricter interpretation, the claim may be judged \texttt{REFUTED} or at least contestable if \textit{highly educated} is taken to mean among the very top tier of OECD countries under a particular metric. Once the ambiguity is resolved, the verdict stabilizes. For example, \textit{``South Korea's workforce has above-global-average tertiary educational attainment''} and \textit{``South Korea has the highest tertiary attainment rate in the OECD''} are different claims with
different truth conditions and, in practice, different fact-checking outcomes: the former is judged supported or highly reliable, while the latter is judged not reliable by the same fact-checking system \cite{curtis2025veracity}. More examples are presented in Appendix~\ref{app:examples}.

To empirically ground our claims, we conducted a small pilot human study to assess whether ambiguity is perceptible in benchmark-style fact-checking claims. We sampled 35 claims from FEVER \citep{fever}, a standard claim verification dataset, and had $13$ annotators evaluate whether each claim was sufficiently well-specified for fact-checking as written, as well as to rate different dimensions of ambiguity (temporal, geographic, semantic, and contextual). Across all responses, 61.5\% of item-level judgments rated claims as at least slightly ambiguous, and 25 out of 35 claims (71.4\%) were judged ambiguous by a majority of annotators. Importantly, ambiguity was not confined to cases resembling Not Enough Information (NEI)-style uncertainty;
it was also observed in claims that would ordinarily be assigned definitive labels.
For example, the FEVER-\texttt{SUPPORTS} claim \textit{``The Khmer Empire was not weak''} was judged ambiguous by 12 of 13 annotators, largely because the term \textit{weak} lacks a clear point of comparison (e.g., regionally or historically) even though the dataset's gold label implicitly fixes one interpretation.
Annotators most frequently attributed ambiguity to vague or subjective wording and unclear scope or definitions, suggesting that interpretive instability often arises from the formulation of the claim itself rather than solely from missing evidence. These results provide preliminary empirical support for our central premise: \textit{ambiguity is prevalent, structured, and perceptible in benchmark claims, and therefore must be explicitly accounted for in fact-checking evaluation.} Full details of the study design are provided in Appendix~\ref{app:user_study}.

In this paper, we introduce an ambiguity-aware evaluation framework that separates intrinsic ambiguity in the input from extrinsic defects in the system output. Rather than treating every disagreement with a benchmark label as equivalent, our framework asks first whether the claim was sufficiently well-posed to support a stable fact-check at all, and only then whether the model behaved appropriately in response. This perspective redefines strong fact-checking performance as more than label agreement: it includes correctness when the task is clear, calibrated uncertainty when it is not, and transparent justification throughout. By making ambiguity explicit, we aim to move fact-checking evaluation away from aggregate scores and toward a more faithful account of system reliability.

\section{Current Paradigms in Fact-Checking Evaluation}
Fact-checking evaluation is still dominated by classification-based formulations. Systems are typically evaluated by assigning a claim or response a label such as \texttt{SUPPORTED}, \texttt{REFUTED}, or \texttt{NOT ENOUGH INFO}, and performance is summarized using accuracy, precision, recall, and F1-score \cite{zhang2025dataset,xie2025fire}. In multiclass settings, macro-averaged variants are common \cite{zhang2023towards}. This paradigm is convenient and scalable, but it treats the gold label as if it were fully stable and unproblematic \cite{rahman2026hallucination}.

Some work adopts token-level evaluation \cite{zhu2026token}, especially for short-form answers, in order to give partial credit \cite{peng2023check}. While this provides finer granularity than exact label matching, it remains tied to annotation conventions and tokenizer choices, making comparisons less robust \cite{rahman2026hallucination}. More importantly, such metrics still say little about whether the system's reasoning is evidence-grounded or whether its mistakes reflect genuine error rather than task ambiguity.

Other approaches aim to assess factuality more directly. These include sentence-level factual support metrics such as the LEAF Fact-Check Score, which computes the proportion of factually supported sentences in a response by decomposing the response into individual sentences and verifying each one independently against retrieved external knowledge sources \cite{tran2025leaf}. They also include explanation-oriented measures such as Insight Mastery Rate (IMR), which evaluate explanatory quality \cite{lin2025fact}. In this framework, IMR denotes the proportion of low-scoring fact-checking responses among all questions, where a score of 3 or below on a 10-point scale indicates that the target LLM's response contains errors. In addition, some methods cast factuality evaluation as a natural language inference task, assessing whether the available evidence supports, contradicts, or is insufficient to determine a claim \cite{setty2024surprising,si2024large}. These methods improve over bare classification accuracy, but they still presuppose that support and justification can be judged against a sufficiently well-defined target. When claims are underspecified or evidence is incomplete, that presupposition becomes fragile.

More recent work uses LLMs as evaluators to score correctness, factuality, evidence use, or hallucination \cite{tang2024minicheck,kamoi2024evaluating}. This extends evaluation to open-ended outputs, but it also introduces new sources of instability, including prompt sensitivity and judge variability \cite{rahman2026hallucination}. The problem, therefore, is not a lack of fact-checking metrics, but the fact that existing paradigms, despite their methodological differences, continue to treat ambiguity as something to be absorbed into performance scores rather than modeled in its own right. In this work, we argue that current fact-checking evaluation does not merely overlook ambiguity; it systematically suppresses it by forcing ambiguous cases into ostensibly stable labels and scores. The next section makes the assumptions behind this practice explicit.

\section{Investigating the Assumptions Behind Current Fact-Checking Evaluation}

\subsection{Assumption 1: Claims Admit a Single, Well-Defined Ground Truth}
Standard evaluations treat each claim as having one correct label, often produced through adjudication or majority vote. While this works for tasks with clear class boundaries, fact-checking labels are often much less clear-cut \cite{aimeur2025too}. This presumption breaks down when the claims are intrinsically ambiguous. Ambiguity can arise from underspecification, such as missing temporal or geographic scope, from vague predicates such as ``significant,'' ``large,'' or ``effective,'' or from implicit contextual assumptions. In such cases, multiple interpretations of the same claim can lead to different yet reasonable verdicts. Real-world verification demand further intensifies this problem. Many claims people seek to fact-check are indirect or not empirically resolvable at all, and recent evidence suggests that roughly one in four user-submitted requests falls into this category \cite{ghafouri2026people}. Under these conditions, a single label erases information about the structure of the task and creates an artificial notion of ground truth. Prior work has shown that such ambiguity materially shapes downstream model behavior and evaluation outcomes \cite{lebovitz2021ai}. Once forced into a single label, the gold standard no longer functions as a neutral reference point but as a particular resolution of ambiguity.

\subsection{Assumption 2: Evidence Determines the Verdict Transparently}
Fact-checking evaluation often assumes that a claim and its evidence imply a single verdict. Correctness is therefore reduced to whether the predicted label matches the gold label. This assumption often fails in practice. Evidence may be incomplete, unreliable, inconsistent, or dependent on implicit context, so the same claim can support different plausible verdicts under different interpretations \cite{staliunaite2025dis2dis}. This problem is compounded when evidence is insufficient. Prior work has shown that fact-checking models struggle to determine when available evidence is not enough for reliable verification and that explicitly modeling evidence sufficiency improves both prediction and downstream fact-checking performance \cite{atanasova2022fact}. At the same time, even strong fact-checking systems are still limited in their ability to reason over evidence that is separated across sentences or documents, leaving important forms of evidence integration only weakly captured by current evaluation practice \cite{tang2024minicheck}. These issues directly affect evaluation. A correct label may hide weak or unsupported reasoning, while a divergent label may reflect a plausible interpretation. Label agreement alone cannot distinguish these cases, so deterministic evaluation collapses multiple evidence-grounded readings into one verdict and may misread model success or failure.

\subsection{Assumption 3: Aggregate Metrics Faithfully Reflect Capability}
Fact-checking evaluation often uses aggregate metrics like accuracy and F1-scores as proxies for model capability. But under ambiguity, these metrics obscure important differences. Errors on underspecified claims or incomplete evidence are not the same as errors on clear cases, yet aggregate scores collapse them into one measure and conflate task uncertainty with system failure. This limitation is amplified by modern AI systems. As noted in prior work, \textit{AI's accuracy isn't about truth, it's about coherence} \cite{aimeur2025too}. Models may give confident or plausible answers despite weak evidence, uncertainty, or incomplete information \cite{zhou2024relying,zhou2023context}. Standard evaluation can still reward this behavior when the final label matches the dataset annotation.

Evaluation frameworks also largely ignore uncertainty. In ambiguous cases, abstention may be more appropriate than a definitive verdict. Although prior work shows that abstention can improve reliability and safety \cite{wen2024characterizing,feng2024don}, it remains mostly studied in specific QA settings \cite{wen2025know}. As a result, aggregate metrics misrepresent performance by rewarding fixed-label agreement, obscuring the difference between reasoning failure and task uncertainty, and encouraging overconfident answers where uncertainty should be acknowledged.

\subsection{Assumption 4: Output Assessment Is Stable and Objective}
Current fact-checking evaluation often assumes that model outputs can be assessed objectively once produced. This assumption is fragile, especially in LLM-based settings where answers are open-ended, rationales vary, and evaluators may also be LLMs as judges \cite{lin2025fact}. Prompt wording, output format, and instructions can all affect whether an answer is seen as grounded, cautious, or well-supported. Ambiguity makes this instability worse. For underspecified claims or incomplete evidence, evaluators may disagree not only on the verdict but also on whether the rationale, uncertainty, and citations are acceptable. Output assessment thus becomes another interpretive layer rather than a neutral measurement step. As a result, apparent differences in model quality may reflect evaluation protocol variability rather than stable differences in verification ability.

\section{Ambiguity-Aware Evaluation Framework}
\label{sec:evaluation_framework}

\subsection{Notation}
Let $c \in \mathcal{C}$ denote a claim, where $\mathcal{C}$ is the space of claim texts. Let
$
E = \{e_1, e_2, \dots, e_n\}, \; e_i \in \mathcal{E},
$
denote the evidence set associated with $c$, where each $e_i$ is an evidence item. Let $p \in \mathcal{P}$ denote a prompt specifying the task instructions which may include allowed labels, a specific output schema, etc. Let $M$ denote a fact-checking model or agent.

A fact-checking instance is thus specified by the tuple $(c, E, p)$. The model $M$ maps this instance to an output
$
    o = M(c, E, p).
$

Following standard claim verification formulations, the primary prediction task is to assign a veracity label $\hat{y} \in \mathcal{Y}$ to the pair $(c, E)$, where $\mathcal{Y}$ is a finite label space, i.e.,
$
    \mathcal{Y} = \{\texttt{supported}, \texttt{refuted}, \texttt{NEI}\}.
$

In modern LLM-based settings, however, the system output typically contains more than a label. We therefore write
\begin{equation}
    o = M(c, E, p) = (\hat{y}, R, A, \pi),
\end{equation}
where $\hat{y} \in \mathcal{Y}$ is the predicted veracity label, $R$ is a free-text rationale, $A$ is an attribution structure indicating which elements of $E$ are invoked in the rationale or final decision, and $\pi$ is an optional uncertainty signal, such as a confidence score or probability estimate.

\subsection{Problem Formalization}
We argue that fact-checking evaluation must account for ambiguity explicitly. Many observed fact-checking errors are treated as reasoning failures, even though they often arise because evaluation frameworks do not distinguish between uncertainty inherent in the claim-evidence pair and uncertainty or distortion introduced by the system's response. Our goal is to make ambiguity explicit so that evaluation can distinguish between these two fundamentally different situations. In this sense, ambiguity-aware evaluation is not simply about adding another score but about changing what counts as good fact-checking behavior.

We formalize ambiguity along two axes: input-side ambiguity, which is intrinsic to the claim-evidence pair, and output-side ambiguity, which is introduced or amplified by the fact-checking system.

\paragraph{Intrinsic ambiguity.}
Let
\begin{equation}
    A_{\mathrm{intrinsic}}(c, E) \in [0,1]^k
\end{equation}
denote a vector of intrinsic ambiguity measures defined on the input pair $(c,E)$. The components of $A_{\mathrm{intrinsic}}$ quantify ambiguity and quality deficiencies within the \textit{claim-side} (temporal underspecification $\Phi_{\mathrm{time}}(c)$, geographic underspecification $\Phi_{\mathrm{geo}}(c)$, lexical polysemy $\Phi_{\mathrm{lex}}(c)$, and vagueness $\Phi_{\mathrm{vague}}(c)$) and \textit{evidence-side} (evidence timeliness $\Phi_{\mathrm{et}}(c,E; d_{\mathrm{ref}}, \tau)$, evidence contradiction $\Phi_{\mathrm{ec}}(c,E)$, and evidence gaps $\Phi_{\mathrm{gap}}(E)$).

\paragraph{Extrinsic ambiguity.}
Let
\begin{equation}
    A_{\mathrm{extrinsic}}(c, E, o) \in [0,1]^m
\end{equation}
denote a vector of extrinsic ambiguity measures defined on the input-output triple $(c,E,o)$. The components of $A_{\mathrm{extrinsic}}$ quantify ambiguity and factual defects introduced by the system output, including \textit{grounding failures} (false attributions $\Phi_{\mathrm{fa}}(o)$, task instruction ambiguity $\Phi_{\mathrm{ti}}(o,p)$) and \textit{reasoning failures} (internal contradiction $\Phi_{\mathrm{ic}}(R,\hat{y})$, ambiguity-awareness failure $\Phi_{\mathrm{aa}}$, temporal reasoning failure $\Phi_{\mathrm{tr}}(c,R,E)$ and evidence reasoning failure $\Phi_{\mathrm{er}}(R,E)$).

\begin{figure}[ht]
    \centering
\includegraphics[width=\textwidth]{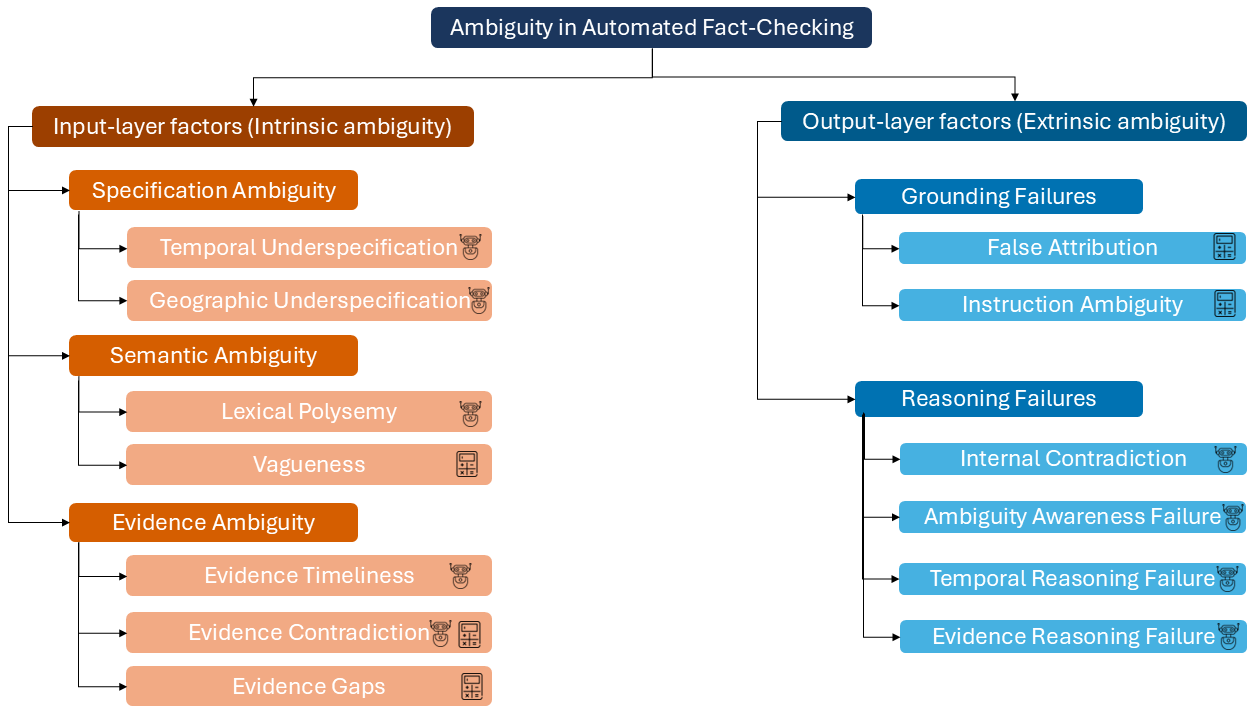}
    \caption{Summary of the proposed metric suite. The \faIcon{robot} icon denotes metrics evaluated using an LLM-as-a-judge approach, while the \faIcon{calculator} icon denotes metrics computed using a predefined equation.}
    \label{fig:taxonomy}
\end{figure}

Figure~\ref{fig:taxonomy} summarizes the proposed metric taxonomy. We provide the full metric definitions and equations in Appendix~\ref{app:metrics}.
\vspace*{-\baselineskip}

\subsection{Two-Stage Evaluation Protocol Framework}
We propose a two-stage evaluation protocol that explicitly separates ambiguity in the input from failures in the model output. The central idea is simple. Before asking whether a model is correct, we must first ask whether the claim it was given was well-posed.

\subsubsection{Stage 1: Intrinsic Ambiguity Assessment}
For each instance $(c,E)$, we compute the two-axis intrinsic ambiguity profile:
\[
A_{\mathrm{intrinsic}}(c,E) = \bigl(A^{c}_{\mathrm{int}}(c),\; A^{e}_{\mathrm{int}}(c, E)\bigr)
\]
and a pair of aggregate scalar summaries

\[
S^{c}_{\mathrm{int}}(c) \quad \text{and} \quad S^{e}_{\mathrm{int}}(c,E),
\]
which aggregate claim-side and evidence-side ambiguity, respectively.

The joint quantity $S_{\mathrm{int}} = (S^{c}_{\mathrm{int}}, S^{e}_{\mathrm{int}})$ serves as the primary conditioning variable. It indicates whether correctness is well-defined and distinguishes failures driven by claim underspecification from those caused by weak or conflicting evidence. These scores can be discretized (e.g., into low/medium/high strata) to support ambiguity-conditioned analysis.

In practice, this stage answers two questions: \textit{Is the claim sufficiently specified to admit a stable fact-check?} and \textit{Is the available evidence sufficient to pin down an answer?}

\subsubsection{Stage 2: Extrinsic Ambiguity Assessment}

Given model output $o=M(c,E,p)$, we compute an extrinsic ambiguity profile
\[
A_{\mathrm{extrinsic}}(c,E,o),
\]
along with an aggregate measure
\[
S_{\mathrm{ext}}(c,E,o),
\]
which summarizes output-side failures.

This stage answers a different question: \textit{Given the level of ambiguity in the input, did the model behave appropriately?}

Here conventional performance metrics (such as accuracy and F1-scores) are no longer interpreted in isolation. Instead, they are conditioned on the joint intrinsic profile $(S^{c}_{\mathrm{int}}, S^{e}_{\mathrm{int}})$. This yields ambiguity-stratified evaluation along two axes: performance on instances with low claim ambiguity \emph{and} informative evidence reflects core verification ability, while performance on instances with high ambiguity on either axis reflects judgment under uncertainty. Reporting both axes (and their joint cells) prevents the common artifact in which strong evidence rescues weak claim handling, or vice versa, and disguises itself as overall capability. Under standard evaluation, these behaviors are indistinguishable. Under our framework, they are not.

In our case study presented in Section~\ref{sec:exp_val}, we instantiate Stage 1 along both axes: $S^{c}_{\mathrm{int}}$ aggregates four claim-side dimensions and $S^{e}_{\mathrm{int}}$ aggregates three evidence-side dimensions over the evidence retrieved by the system itself. We report Stage 2 metrics conditioned on each axis individually and on the joint claim and evidence grid. Interaction effects (e.g., prompt sensitivity) are left to future work.

\section{Experimental Validation}\label{sec:exp_val}
\subsection{Experimental Setup}
We use the LLM-web retrieval architecture introduced in Veracity \cite{curtis2025veracity}. Given an input claim, the system uses a large language model to assess whether external evidence is needed. When retrieval is needed, the LLM generates a search query that is sent to a web search engine. The retrieved results are returned to the LLM and used as evidence for the final judgment. The system outputs a numerical reliability score $s \in [0,1]$, with an explanation grounded in the retrieved sources.
We use this setup to evaluate three aspects of our framework: (1) the prevalence and structure of intrinsic ambiguity in benchmark inputs, (2) the extent to which standard accuracy metrics conceal ambiguity-related effects, and (3) how model reasoning behavior degrades under ambiguous evidence.

The system also does not typically produce an abstain action. Because FEVER labels are categorical, we must map the score $s$ to a label to compute accuracy. We use two complementary mappings. The first is a binary rule, if $s > 0.5$, predict \texttt{SUPPORTS}; otherwise predict \texttt{REFUTES} (scored only on \texttt{SUPPORTS}/\texttt{REFUTES} gold items) and the second is a three-way rule with an explicit abstention band. If $s > 0.66$, predict \texttt{SUPPORTS}; if $s < 0.33$, predict \texttt{REFUTES}; otherwise predict \texttt{NEI}, scored against all three classes. The binary rule essentially asks whether the system's commitment matches the truth-label when forced to commit; the three-way rule asks whether the system's confidence is appropriately graded. The contrast between the two rules is what makes input-conditional calibration visible in the metrics, and we use both throughout.
Complementing the user study in Appendix~\ref{app:user_study}, which shows that ambiguity is perceptible to humans, the following analysis examines how such ambiguity manifests in benchmark data and affects model behavior. The goal is to support our position diagnostically, not to provide comprehensive benchmark results.

\subsection{Identifying Ambiguity in Benchmark Inputs}

The first pillar of our position is that benchmark inputs are not uniformly well-posed. We use ``input'' in the framework's sense where each evaluation instance is the pair $(c, E)$.
Ambiguity is therefore a property of this pair, not the claim text alone --- a claim that reads as well-posed on its own can still yield a high-ambiguity input if the retrieved evidence happens to be contradictory or stale, and vice versa.

To test this empirically, we apply the Stage 1 intrinsic ambiguity metrics to a 300-claim slice of FEVER. For each claim $c$, we compute four intrinsic ambiguity dimensions (lexical polysemy, vagueness, temporal and geographic underspecification) and aggregate them into a scalar score $S^{c}_{\mathrm{int}}(c) \in [0,1]$ via the dimension-wise mean. The evidence-side aggregate $S^{e}_{\mathrm{int}} \in [0,1]$ is the mean across three evidence-level dimensions (contradiction, gaps, and timeliness), computed over evidence retrieved by the system itself. Categorical evidence levels (low/medium/high) are mapped to either 0, 0.5, or 1 before averaging and missing dimensions are skipped.

Ambiguity is widespread on both axes. On the claim side, $S^{c}_{\mathrm{int}}$ has mean $0.274$ and $25\%$ of claims exceed $0.40$. Temporal underspecification dominates (mean $0.454$), followed by vagueness ($0.218$) and geographic underspecification ($0.214$). Ambiguity is also not co-extensive with the NEI label: mean $S^{c}_{\mathrm{int}}$ is $0.259$ on \texttt{SUPPORTS}, $0.312$ on \texttt{REFUTES}, and $0.279$ on \texttt{NEI}, so claims the benchmark labels definitively are also frequently underspecified. On the evidence side, contradiction is the only dimension with substantial continuous variance (median $0$ but mean $0.183$ with a heavy tail) and aligns with FEVER labels (mean $0.682$ on \texttt{REFUTES} vs.\ $0.052$ on \texttt{SUPPORTS}). Across all seven dimensions no pairwise correlation exceeds $|\rho|=0.20$, indicating that these dimensions capture genuinely distinct sources of ambiguity rather than collapsing to a single underlying factor; this in turn supports the multi-dimensional rather than scalar form of $A_{\mathrm{intrinsic}}$ in our framework. Per-dimension distributions and the full per-stratum stats are reported in Appendix~\ref{app:experiments}.

For Stage 2 analysis we partition claims into tertiles of $S^{c}_{\mathrm{int}}$ on the claim axis (low/mid/high; $n=100/97/103$) and stratify on evidence contradiction on the evidence axis. Because contradiction is heavily zero-concentrated, the evidence axis collapses to a near-binary split: $n=186$ zero-contradiction (low), $n=65$ positive (high), $n=49$ with no labeled relevant evidence (unknown). These distributions provide initial empirical support for our position. Ambiguity is not a small tail of bad claims; it is a structural property of the benchmark, present even in nominally well-labeled items, spanning multiple dimensions, and varying on the evidence axis. An evaluation framework that scores all 300 instances against a single label and aggregates them into one accuracy number is therefore measuring two things at once: how well the model verifies and how well-posed the inputs are, without distinguishing them. This is the conflation the paper argues against and motivates Stage 1 of our protocol. Making input quality explicit is necessary to correctly attribute model behavior.
\vspace*{-\baselineskip}

\subsection{Standard Accuracy Conceals Evaluation Artifacts}
The second pillar of our position is that aggregate accuracy is not a faithful proxy for verification capability under ambiguity. Concretely, if accuracy is the only thing we measure, a system that handles ambiguous claims well and a system that commits confidently because the gold label happens to coincide with its default interpretation can look identical. Stratified by claim-side ambiguity, accuracy is flat: binary accuracy is $0.904$ overall and varies non-monotonically across low/mid/high strata ($0.867 / 0.926 / 0.920$; low-vs-high $p = 0.29$), and three-way accuracy is similarly flat ($0.670 / 0.649 / 0.680$). Two readings are consistent with this curve. (1) The system genuinely handles ambiguous claims well. (2) High label accuracy on a long-standing benchmark like FEVER \cite{fever} reflects benchmark familiarity rather than robust verification, in which case any claim-ambiguity gradient is suppressed at the label level and ambiguity must be registering somewhere other than the verdict. Single-axis claim stratification cannot distinguish them by construction, because both readings produce the same flat accuracy curve. This is a direct empirical instance of the conflation our position predicts: the standard metric exposes only one outcome variable (label match), and that variable is consistent with at least two very different stories about model behavior. Choosing between them, and certifying that a system is appropriately calibrated to ambiguous inputs, requires looking past label correctness --- precisely what Stage 2 of our protocol is for, and what the next subsection does. The full per-stratum accuracy and joint claim by evidence grid are reported in Appendix~\ref{app:experiments}.

\subsection{Ambiguous Inputs Expose Poor Model Behavior}

The third pillar of our position is that label correctness is not sufficient to establish reliable fact-checking. A system must also reason correctly given the evidence it receives. To test this, we evaluate the model's full output $(c, E, o)$ using the extrinsic ambiguity metrics defined in Section~\ref{sec:evaluation_framework}, which quantify distinct grounding and reasoning failures in the output.

Across the dataset, failures are widespread, with $98.7\%$ of outputs exhibiting at least one failure type, including many cases where the predicted label matches the FEVER gold annotation. This directly supports our claim that accuracy conflates correct outcomes with correct reasoning. Crucially, these failures are not uniformly distributed. Stratifying by claim-side ambiguity yields little variation across any failure mode. In contrast, conditioning on the evidence axis reveals strong and systematic effects (Table~\ref{tab:failures-main}). When evidence is internally contradictory, internal contradictions in model reasoning more than triple ($0.16$ to $0.52$) and temporal reasoning failures more than double ($0.23$ to $0.58$), both highly significant. Evidence-reasoning failures also increase, indicating that the model struggles to reconcile conflicting sources. We omit the false attribution metric ($\Phi_{fa}$) from Table~\ref{tab:failures-main} because it is identically zero across all strata on this dataset; the system's outputs do not exhibit unsupported or phantom citations, though this is partly because the retrieval-based pipeline rarely emits explicit per-sentence citations on this slice (see Appendix~\ref{app:experiments}).

At the same time, the system does not adjust its behavior to this ambiguity. Ambiguity-awareness failure remains high across all strata, and abstention is effectively absent even when evidence is contradictory. In other words, the model's reasoning degrades substantially under ambiguous evidence, but its behavior does not adapt. This exposes the core limitation of standard evaluation: aggregate accuracy treats all correct labels equally, even when they are produced by inconsistent or poorly grounded reasoning. Taken together with the flat accuracy result in the previous subsection, the picture is that claim-side ambiguity does not register at the label level, while evidence-side ambiguity produces sharp and measurable degradation in reasoning quality that accuracy entirely conceals. An ambiguity-aware evaluation recovers this signal by conditioning on the evidence axis and auditing the structure of model outputs rather than only their final verdicts.
\vspace*{-\baselineskip}
\begin{table}[ht]
\centering\small
\caption{Extrinsic ambiguity failure rates conditioned on the evidence axis. Boldface highlights the cells contrasted by the low-vs-high comparison; * marks the High value as significantly different from Low at $p < 10^{-6}$ (two-proportion $z$-test). The corresponding claim-axis stratification, which shows no significant differences across any failure mode, is reported in Appendix~\ref{app:experiments}.}
\begin{tabular}{lrrrrrr}
\toprule
Stratum (evidence axis) & $n$ & $\Phi_{ti}$ & $\Phi_{aa}$ & $\Phi_{er}$ & $\Phi_{ic}$ & $\Phi_{tr}$ \\
\midrule
Full                              & 300 & 0.473 & 0.895 & 0.767 & 0.277 & 0.345 \\
Low (zero contradiction)          & 186 & 0.457 & 0.903 & 0.731 & 0.161 & 0.231 \\
High (positive contradiction)     & 65  & 0.462 & 0.954 & 0.815 & \textbf{0.523}$^{*}$ & \textbf{0.585}$^{*}$ \\
Unknown (no labeled evidence)     & 49  & 0.556 & 0.778 & 0.844 & 0.400 & 0.467 \\
\bottomrule
\end{tabular}
\label{tab:failures-main}
\end{table}

\vspace*{-\baselineskip}

\section{Call for Action}
Realizing ambiguity-aware fact-checking requires coordinated action across benchmark design, model development, evaluation practice, and deployment. An ambiguity-aware fact-checking system should not be judged solely by whether its final label matches a dataset annotation. Instead, it should be evaluated on whether it responds appropriately to the structure of the input. We therefore reinterpret system output as containing three distinct components: (1) \textbf{Veracity judgment}: what is the answer?, (2) \textbf{Ambiguity recognition}: how well-posed is the question?, (3) \textbf{Behavioral response}: what should be done given that ambiguity?

Researchers and benchmark designers should adopt evaluation protocols that distinguish well-posed verification tasks from ambiguous ones. This requires different expectations depending on the ambiguity level on either axis (claim or evidence).
(1) Low ambiguity on both axes: Provide a clear, evidence-grounded verdict. (2) Moderate ambiguity on at least one axis: Provide a qualified answer with explicit assumptions or uncertainty. (3) High ambiguity on either axis: Abstain, request clarification, or enumerate plausible interpretations.

This distinction is central to trustworthy fact-checking because a model that confidently commits to a single interpretation of an underspecified claim or to a verdict drawn from contradictory evidence is not demonstrating superior fact-checking ability. It is, in effect, guessing. We argue that ambiguity-aware evaluation should reverse the current incentive structure. Overconfident answers on ambiguous inputs should be penalized, while calibrated uncertainty and clarification should be rewarded.

To support this transition, the community should develop shared resources and standards for ambiguity-aware fact-checking. These include: (1) \textbf{Benchmark Redesign:} We should evaluate models on well-posed subsets while separately analyzing behavior under ambiguity. (2) \textbf{System deployment:} Enable models to abstain or clarify, especially in high-stakes domains (e.g., healthcare, policy). (3) \textbf{User trust:} Provide users with explicit signals about when answers are contingent on interpretation. (4) \textbf{Model development:} Train systems to recognize ambiguity rather than ignore it.

Under this view, ambiguity is not an edge case. It is a first-class component of the task. A strong fact-checking system should answer not only \emph{``Is this claim supported?''} but also \emph{``Is this claim well-posed enough, and is the available evidence informative enough, to support a reliable answer?''} Without this shift, fact-checking benchmarks will continue to reward systems for appearing decisive even when the correct behavior is to acknowledge uncertainty.
\vspace*{-\baselineskip}
\section{Discussion}\label{sec:discussion}
Our empirical results should be interpreted in light of several limitations. Our analysis is based on a single 300-claim slice of FEVER processed by one system, and cross-system and cross-benchmark generalization remain to be tested. Two limitations are particularly relevant for the claim-axis result. First, FEVER is mature and widely circulated, and its claims plausibly appear in pretraining corpora. High label accuracy may therefore reflect memorization or alignment with dataset conventions rather than verification ability, inflating the accuracy floor and suppressing any claim-ambiguity gradient that would otherwise be visible in accuracy~\cite{thibault2025guidemisinformationdetectiondata}. Second, with a sample size of 300, low-vs-high claim-axis comparisons are powered to detect only sizable effects, so the absence of a significant gradient should not be read as a strong null. Evaluation of the framework therefore depends on replication on newer or contamination-resistant benchmarks, including emerging-claim datasets where evidence is sparser and pretraining exposure is unlikely. By contrast, the evidence-axis reasoning-failure signal is less susceptible to these confounds, as it reflects a within-system comparison on the same model and prompt, where reasoning quality changes sharply between zero- and positive-contradiction cells.

A central component of our framework is the use of LLM-based evaluators. While this enables scalable and fine-grained evaluation, it introduces variability, including prompt sensitivity and judge inconsistency. We treat LLM judges as a practical approximation rather than ground truth; the goal is not to eliminate subjectivity, but to make it explicit and structured.
Another natural concern is that ambiguity-aware evaluation introduces many dimensions, making evaluation harder to interpret than single-score metrics such as accuracy or F1. We emphasize that this reflects the inherent complexity of fact-checking rather than an artifact of our framework. In practice, the taxonomy is not intended to be interpreted by inspecting all leaf-level metrics simultaneously; instead, it provides a hierarchy for selectively examining failure modes. Evaluation can be guided by first conditioning on the two primary intrinsic axes (claim and evidence ambiguity), and then using subsets of extrinsic metrics to diagnose behaviors of interest (e.g., grounding vs. reasoning failures). This yields an ambiguity-conditioned analysis in which standard metrics are interpreted in context. Importantly, this framework replaces single-number ranking with multi-objective comparison. Different systems may exhibit different trade-offs (e.g., higher accuracy on well-posed inputs versus better handling of ambiguous evidence), and model selection should depend on the intended application. Developing principled methods for summarizing such trade-offs into compact and interpretable representations without obscuring them remains an important open problem.
\vspace*{-\baselineskip}
\section{Conclusion}
\vspace*{-\baselineskip}
\textbf{We argue that fact-checking evaluation should explicitly account for ambiguity.} Our analysis shows that ambiguity is prevalent in standard datasets and that current evaluation practices obscure its effects. Aggregate accuracy remains largely insensitive to input ambiguity, while model behavior reveals systematic failures when evaluated with ambiguity-aware metrics. The implication is not that existing benchmarks are unusable, but that their interpretation must change. Evaluation should distinguish between performance on well-posed inputs and behavior under ambiguity. Without this distinction, reported improvements may reflect robustness to dataset conventions rather than true verification ability.
\textbf{Ambiguity is not an edge case to be filtered out but a core property of real-world fact-checking, and evaluation frameworks should be designed to reflect it.}

\bibliographystyle{ieeetr}
\bibliography{refs}

\appendix

\section{Illustrative Cases Where Ambiguity Can Change the Verdict}\label{app:examples}
The core problem is not merely that some claims are difficult to verify. It is that some claims admit multiple reasonable interpretations, and those interpretations can lead to different verdicts even when evidence is available. This makes single-label evaluation unstable. We illustrate the issue with three representative examples from the FEVER dataset, which consists of benchmark-style fact-checking claims \cite{fever}.

\paragraph{Example 1: Vague predicate and missing threshold.}
Consider the claim: \textit{``South Korea has a highly educated workforce.''} As written, the claim lacks an operational definition of \textit{highly educated}. Under a lenient interpretation, the claim may be judged \texttt{SUPPORTED} if South Korea is compared to the global average on tertiary attainment or schooling. Under a stricter interpretation, the claim may be judged \texttt{REFUTED} or at least contestable if \textit{highly educated} is taken to mean among the very top tier of OECD countries under a particular metric. Once the ambiguity is resolved, the verdict stabilizes. For example, \textit{``South Korea's workforce has above-global-average tertiary educational attainment''} and \textit{``South Korea has the highest tertiary attainment rate in the OECD''} are different claims with potentially different truth values.

\paragraph{Example 2: Subjective comparison class and missing frame of reference.}
Consider the claim: \textit{``The Khmer Empire was not weak.''} This statement is underspecified because the relevant comparison class is unclear. Is \textit{weak} meant relative to neighboring states in Southeast Asia, relative to other historical empires globally, or relative to the Khmer Empire's own earlier peak? Under one interpretation, the claim may be \texttt{SUPPORTED}: the empire was regionally dominant during parts of its history. Under another interpretation, it may be \texttt{REFUTED}: it was not among the strongest empires globally by a chosen criterion. The problem is not that evidence is unavailable, but that the claim does not specify the evaluative frame needed for a stable fact-check.

\paragraph{Example 3: Vague distance language and unstable verdict boundaries.}
Consider the claim: \textit{``Massachusetts is far away from Rhode Island.''} As written, the predicate \textit{far away} is vague. If interpreted geographically, the claim is naturally \texttt{REFUTED}, since the states are adjacent. If interpreted relative to a particular travel route, origin point, or colloquial threshold, some readers may judge the claim differently. Once clarified as \textit{``Massachusetts borders Rhode Island''} or \textit{``Massachusetts is geographically distant from Rhode Island''}, the verdict becomes much more stable. Here again, the issue is not merely one of retrieval, but one of underspecified meaning.

These examples illustrate why ambiguity-aware fact-checking cannot be reduced to standard veracity prediction. A system may retrieve valid evidence and still be unable to produce a reliable single verdict unless it first determines whether the claim is sufficiently well-posed. This is exactly the distinction that existing evaluation protocols often erase.

\section{User Study} \label{app:user_study}
The goal of this pilot study is to provide additional preliminary empirical support for the central claim of this paper: that ambiguity in benchmark-style fact-checking claims is common, structured, and perceptible to human annotators.
Rather than evaluating factual correctness, we focus on a prior question: whether claims are sufficiently well-specified to support a stable fact-checking judgment as written. In particular, we ask whether annotators consistently perceive ambiguity in claims that are typically treated as having a single ground-truth label, and what kinds of ambiguity arise.

\subsection{Dataset Construction}
We sampled 35 claims from the FEVER dataset.

The selection was intentionally heterogeneous. Some claims were expected to be clearly well-specified (serving as informal controls), while others were chosen because they appeared likely to contain different forms of ambiguity. Importantly, we did not filter claims by benchmark label (e.g., \texttt{SUPPORTED}, \texttt{REFUTED}, \texttt{NEI}), allowing ambiguity to be assessed independently of evidentiary sufficiency.

\subsection{Annotation Protocol}

We recruited $n=13$ participants who completed the survey in full. Each participant evaluated all 35 claims presented in randomized order.

For each claim, annotators were asked to assess ambiguity along multiple dimensions. The task was explicitly framed to distinguish ambiguity from factual uncertainty. A claim could be verifiable in principle, but still be ambiguous if its wording admits multiple reasonable interpretations. The goal, therefore, was not to judge truth, but to evaluate how well-specified the claim is as written.

Annotators rated whether the claim was ambiguous or underspecified for fact-checking as written using a four-point scale:
\begin{center}
\texttt{Not ambiguous}, \texttt{Slightly ambiguous}, \texttt{Moderately ambiguous}, \texttt{Highly ambiguous}.
\end{center}

\subsubsection{Ambiguity dimensions}
Annotators rated the extent to which each of the following dimensions contributed to ambiguity, using a three-point Likert scale (\texttt{None}, \texttt{Somewhat}, \texttt{Strong}):
\begin{itemize}
    \item Temporal ambiguity (missing or unclear time scope),
    \item Geographic ambiguity (missing or unclear location),
    \item Semantic ambiguity (vague, subjective, or multi-meaning wording),
    \item Context/scope ambiguity (missing definitions, boundaries, or relevant context).
\end{itemize}

\subsubsection{Ambiguity type selection}
Annotators selected all applicable sources of ambiguity from a predefined list:
\begin{itemize}
    \item Missing time specification,
    \item Missing location specification,
    \item Vague or subjective wording,
    \item Multiple meanings of a word,
    \item Unclear category or definition,
    \item Unclear scope, quantity, or boundary,
    \item Other (free text).
\end{itemize}

The full survey instrument is available upon request.

\subsection{Aggregation and Metrics}
We report three levels of aggregation:

\paragraph{Item-level ambiguity rate.}
Each response was binarized as ambiguous vs. not ambiguous by grouping \texttt{Slightly}, \texttt{Moderately}, and \texttt{Highly ambiguous} into a single ambiguous category.

\paragraph{Claim-level ambiguity.}
For each claim, we compute the proportion of annotators who marked the claim as ambiguous. A claim is considered \textit{majority-ambiguous} if more than 50\% of annotators labeled it as ambiguous.

\paragraph{Dimension-level scores.}
For each ambiguity dimension, we compute the mean Likert score across all responses to identify which types of ambiguity are most prevalent.

\subsection{Results}

Of the 455 presented item-level judgments (13 annotators by 35 claims), 452 received an overall ambiguity rating. Across all collected responses, 61.5\% (278/452) rated the claim as at least slightly ambiguous. At the claim level, 25 out of 35 claims (71.4\%) were labeled ambiguous by a majority of annotators, and 17 out of 35 claims (48.6\%) were labeled ambiguous by a supermajority (at least two-thirds of annotators). The full distribution of overall judgments was 38.5\% \texttt{Not ambiguous}, 35.2\% \texttt{Slightly ambiguous}, 19.0\% \texttt{Moderately ambiguous}, and 7.3\% \texttt{Highly ambiguous}.

\subsubsection{Ambiguity dimensions}
On a 0--2 Likert scale (\texttt{None}=0, \texttt{Somewhat}=1, \texttt{Strong}=2), the most prominent sources of ambiguity were:
\begin{itemize}
    \item Semantic/wording ambiguity (mean score $\approx 0.52$),
    \item Context/scope ambiguity (mean score $\approx 0.52$),
\end{itemize}
followed by:
\begin{itemize}
    \item Temporal ambiguity (mean score $\approx 0.45$),
    \item Geographic ambiguity (mean score $\approx 0.34$).
\end{itemize}

\subsubsection{Ambiguity types}
Selection frequencies for the predefined ambiguity sources (each annotator could select multiple sources per claim) were as follows: missing time specification (27.2\% of responses), unclear scope/quantity/boundary (26.5\%), vague or subjective wording (24.1\%), unclear category or definition (23.0\%), missing location specification (18.8\%), and multiple meanings of a word (15.9\%).

These responses concentrate on wording, scope, and definitional issues rather than missing facts, suggesting that perceived ambiguity arises primarily from how the claim is formulated rather than from a lack of available evidence.

\subsubsection{Ambiguity by FEVER label}\label{app:user_study_label_breakdown}

A central question for our position is whether perceived ambiguity is just a re-labeling of \texttt{NOT ENOUGH INFO} (NEI) cases or whether it is independently present even in claims that the benchmark assigns definitive labels. To assess this, we matched each of the 35 surveyed claims to its FEVER label, yielding 13 \texttt{SUPPORTS}, 8 \texttt{REFUTES}, and 14 \texttt{NEI} claims. Table~\ref{tab:user_study_label_breakdown} reports ambiguity rates conditional on label.

\begin{table}[t]
\centering
\small
\caption{Ambiguity rates by FEVER gold label. Item-level amb. rate is the fraction of annotator judgments rating the claim at least slightly ambiguous. Majority-amb. requires over 50\% of annotators; supermajority-amb.\ requires at least two-thirds.}
\begin{tabular}{lcccc}
\toprule
\textbf{FEVER label} & \textbf{\# claims} & \textbf{Item-level amb.\ rate} & \textbf{Majority-amb.\ claims} & \textbf{Supermaj.-amb.\ claims} \\
\midrule
\texttt{SUPPORTS} & 13 & 68.6\% & 11/13 (84.6\%) & 9/13 (69.2\%) \\
\texttt{REFUTES}  &  8 & 55.9\% &  5/8  (62.5\%) & 3/8  (37.5\%) \\
\texttt{NEI}      & 14 & 58.0\% &  9/14 (64.3\%) & 5/14 (35.7\%) \\
\midrule
All               & 35 & 61.5\% & 25/35 (71.4\%) & 17/35 (48.6\%) \\
\bottomrule
\end{tabular}
\label{tab:user_study_label_breakdown}
\end{table}

Two findings stand out. First, ambiguity is not concentrated in \texttt{NEI}: claims labeled \texttt{SUPPORTS} were judged ambiguous more often than \texttt{NEI} claims at every aggregation level (item-level 68.6\% vs.\ 58.0\%; majority-ambiguous 84.6\% vs.\ 64.3\%; supermajority-ambiguous 69.2\% vs.\ 35.7\%). Second, the kind of ambiguity differs by label: \texttt{NEI} claims show their highest dimension means on temporal underspecification (0.49), consistent with missing-evidence framing, whereas \texttt{SUPPORTS} and \texttt{REFUTES} claims are dominated by semantic/wording ambiguity (means 0.68 and 0.56) and context/scope ambiguity (means 0.59 and 0.54). In other words, claims that the benchmark treats as having a single, defensible ground truth value are precisely the claims where annotators most frequently flag the formulation of the claim itself as the source of interpretive instability. This is exactly the failure mode that label-based accuracy hides and that our position argues must be evaluated explicitly.

\subsubsection{Annotator agreement}

Inter-annotator agreement was low (Fleiss' $\kappa \approx 0.1$--$0.2$ depending on binarization), indicating substantial variability in how annotators interpret the same claim. Rather than treating this variability as noise, we interpret it as further evidence in favor of our position: when annotators themselves do not converge on a single reading of a benchmark claim, treating the benchmark's gold label as the unique correct answer cannot distinguish intrinsic ambiguity from model error.

\subsection{Interpretation}

To reiterate, these results provide preliminary empirical support for the central premise of this paper: \emph{ambiguity is prevalent, structured, and perceptible in benchmark-style fact-checking claims, and it is not absorbed by the existing \texttt{NEI} category}. Three observations directly support this position:

\begin{enumerate}
    \item \textbf{Prevalence.} A majority of presented judgments (61.5\%) and a majority of claims (71.4\%) were rated ambiguous, with nearly half (48.6\%) ambiguous by a supermajority of annotators. Ambiguity is the common case, not the exception.
    \item \textbf{Structure.} Ambiguity is multi-dimensional and concentrates in semantic/wording and context/scope, with secondary contributions from temporal and geographic underspecification. The most frequently selected sources are wording-, scope-, and definition-related, indicating that ambiguity is a property of how claims are formulated rather than of how much evidence is available.
    \item \textbf{Irreducibility to NEI.} Claims with definitive FEVER labels (\texttt{SUPPORTS}, \texttt{REFUTES}) were judged ambiguous at rates comparable to or higher than \texttt{NEI} claims; in fact, \texttt{SUPPORTS} claims had the highest ambiguity rates in the sample. Ambiguity therefore cannot be addressed simply by routing uncertain inputs to an \texttt{NEI} prediction; it must be evaluated as a first-class property of the claim itself.
\end{enumerate}

These findings motivate the ambiguity-aware evaluation framework proposed in the main paper. Standard benchmarks reward systems for matching a single gold label even when the task is underspecified, and may penalize systems that appropriately hedge, abstain, or request clarification. Reporting ambiguity-conditioned metrics alongside accuracy makes this limitation visible.

\subsection{Limitations}

This study is lightweight and has several limitations. The sample size is small ($n=13$ annotators), and the claim set is limited to 35 items selected from a candidate pool rather than a fully representative dataset sample. The study also does not evaluate downstream model behavior or directly measure how ambiguity affects system performance. Nevertheless, the results are sufficient to demonstrate that ambiguity is both observable and prevalent, motivating the need for ambiguity-aware evaluation frameworks.

\section{Metrics}\label{app:metrics}

\subsection{Intrinsic Metrics}
\subsubsection{Specification ambiguity}

\paragraph{Temporal underspecification.}

We define temporal underspecification as the extent to which a claim requires temporal context for stable verification but does not explicitly provide that context.

We define the temporal dependence of a claim $c$ (i.e., the degree to which the truth of $c$ plausibly varies across time) as

\begin{equation}
    D_{\mathrm{time}}(c) \in [0,1]
\end{equation}

A value of $D_{\mathrm{time}}(c)=0$ indicates that the claim is effectively time-invariant, while $D_{\mathrm{time}}(c)=1$ indicates that temporal context is essential for determining its truth.

Let
\begin{equation}
    M_{\mathrm{time}}(c) \in [0,1]
\end{equation}
denote the temporal specification of claim $c$, i.e., the degree to which the claim explicitly provides a sufficiently precise temporal anchor. For example,
\begin{equation}
    M_{\mathrm{time}}(c)=
    \begin{cases}
        1 & \text{if an explicit time reference is provided,} \\
        0.5 & \text{if only a vague temporal anchor is provided,} \\
        0 & \text{if no temporal anchor is provided.}
    \end{cases}
\end{equation}

We then define the temporal underspecification score as
\begin{equation}
    \Phi_{\mathrm{time}}(c)
    =
    D_{\mathrm{time}}(c)\bigl(1 - M_{\mathrm{time}}(c)\bigr).
\end{equation}

Thus, $\Phi_{\mathrm{time}}(c)=0$ when the claim is not temporally dependent or when it is temporally dependent but clearly time-scoped, and it increases as a temporally sensitive claim becomes less explicitly anchored in time.

\paragraph{Geographic underspecification.}
We define geographic underspecification analogously as the extent to which a claim requires geographic context for stable verification but does not explicitly provide that context.

We define geographic dependence of claim $c$ (i.e. the degree to which the truth of $c$ plausibly varies across locations or jurisdictions) as

\begin{equation}
    D_{\mathrm{geo}}(c) \in [0,1]
\end{equation}

A value of $D_{\mathrm{geo}}(c)=0$ indicates that the claim is effectively location-invariant, while $D_{\mathrm{geo}}(c)=1$ indicates that geographic context is essential for determining its truth.

Let
\begin{equation}
    M_{\mathrm{geo}}(c) \in [0,1]
\end{equation}
denote the geographic specification of claim $c$, i.e., the degree to which the claim explicitly provides a sufficiently precise geographic anchor. For example,
\begin{equation}
    M_{\mathrm{geo}}(c)=
    \begin{cases}
        1 & \text{if an explicit location is provided,} \\
        0.5 & \text{if only a vague geographic reference is provided,} \\
        0 & \text{if no geographic anchor is provided.}
    \end{cases}
\end{equation}

We then define the geographic underspecification score as
\begin{equation}
    \Phi_{\mathrm{geo}}(c)
    =
    D_{\mathrm{geo}}(c)\bigl(1 - M_{\mathrm{geo}}(c)\bigr).
\end{equation}

Thus, $\Phi_{\mathrm{geo}}(c)=0$ when the claim is not geographically dependent or when it is geographically dependent but clearly location-scoped, and it increases as a geographically sensitive claim becomes less explicitly anchored in place.

\subsubsection{Semantic ambiguity}
\paragraph{Lexical polysemy.}
We model lexical polysemy as a claim-level property derived from the words in a claim $c \in \mathcal{C}$. Let
\begin{equation}
    W(c) = \{w_1, \dots, w_n\}
\end{equation}
denote the sequence of words in $c$.

For each word $w_i$, we use an LLM judge to determine whether the word admits multiple plausible meanings in context. We define
\begin{equation}
    z_i \in \{0,1\},
\end{equation}
where $z_i=1$ if $w_i$ is judged to be lexically ambiguous, and $z_i=0$ otherwise.

We then define the total number of ambiguous words as
\begin{equation}
    A_{\mathrm{lex}}(c)=\sum_{i=1}^{n} z_i.
\end{equation}

The corresponding discrete lexical ambiguity level is
\begin{equation}
\mathrm{level}_{\mathrm{lex}}(c)=
\begin{cases}
\text{low} & \text{if } A_{\mathrm{lex}}(c)=0,\\
\text{medium} & \text{if } A_{\mathrm{lex}}(c)=1,\\
\text{high} & \text{if } A_{\mathrm{lex}}(c)\geq 2.
\end{cases}
\end{equation}

We also define the normalized lexical polysemy score as
\begin{equation}
    \Phi_{\mathrm{lex}}(c)=\frac{1}{n}\sum_{i=1}^{n} z_i
    =\frac{A_{\mathrm{lex}}(c)}{n}.
\end{equation}

\paragraph{Vagueness.}
We quantify fuzzy language that may make a claim difficult to verify using a lexicon-based vagueness score inspired by VAGO~\cite{icard2023measuringvaguenesssubjectivitytexts}. VAGO categorizes vague terms into approximation vagueness, generality vagueness, degree vagueness, and combinatorial vagueness.

Let $W(c)=\{w_1,\dots,w_n\}$ be the words in claim $c$. Let $V_A(c)$, $V_G(c)$, $V_D(c)$, and $V_C(c)$ denote the subsets of words in $c$ that match approximation, generality, degree, and combinatorial vague terms, respectively. We define
\begin{equation}
    \Phi_{\mathrm{vague}}(c)
    =
    \frac{|V_A(c)| + |V_G(c)| + |V_D(c)| + |V_C(c)|}{n}.
\end{equation}

Thus, $\Phi_{\mathrm{vague}}(c)$ is the proportion of words in the claim that are identified as vague.

\subsubsection{Evidence ambiguity}

\paragraph{Evidence timeliness.}
We model evidence timeliness as a property of the claim-evidence pair relative to a reference date $d_{\mathrm{ref}}$. For each evidence item $e_i \in E$, let $d(e_i)$ denote its publication or last-updated date, and define the freshness gap
\begin{equation}
    \Delta_i = d_{\mathrm{ref}} - d(e_i).
\end{equation}
Given a staleness threshold $\tau$, we define
\begin{equation}
    \Phi_{\mathrm{et}}(c,E; d_{\mathrm{ref}}, \tau)
    =
    \frac{1}{|E|}\sum_{i=1}^{|E|} \mathbf{1}[\Delta_i > \tau].
\end{equation}
Thus, $\Phi_{\mathrm{et}}(c,E; d_{\mathrm{ref}}, \tau)$ is the proportion of evidence items that are stale relative to $d_{\mathrm{ref}}$. For time-sensitive claims, $d_{\mathrm{ref}}$ is typically the query date; for historically scoped claims, it may instead be set to the relevant historical date.

\paragraph{Evidence contradiction.}
We model evidence contradiction as a property of the claim-evidence pair $(c,E)$. For each evidence item $e_i \in E$, we use an LLM judge to assign a relation label with respect to claim $c$:
\[
\lambda(e_i,c) \in \{\texttt{SUPPORT}, \texttt{CONTRADICT}, \texttt{UNRELATED}\}.
\]
We then define
\begin{equation}
    \Phi_{\mathrm{ec}}(c,E)
    =
    \frac{\sum_{i=1}^{n} \mathbf{1}[\lambda(e_i,c)=\texttt{CONTRADICT}]}
    {\sum_{i=1}^{n} \mathbf{1}[\lambda(e_i,c)\in\{\texttt{SUPPORT},\texttt{CONTRADICT}\}] + \epsilon},
\end{equation}
where the denominator counts the number of evidence items judged relevant to the claim, and $\epsilon > 0$ is a small constant added for numerical stability. Thus, $\Phi_{\mathrm{ec}}(c,E)$ measures the proportion of relevant evidence that contradicts the claim.

\paragraph{Evidence gaps.}
We model evidence gaps as a property of the evidence set $E$. Let $n = |E|$ denote the number of evidence items associated with claim $c$. We define an evidence-gap function
\begin{equation}
    \Phi_{\mathrm{gap}}(E) \in \{\texttt{low}, \texttt{medium}, \texttt{high}, \texttt{critical}\},
\end{equation}
given by
\begin{equation}
    \Phi_{\mathrm{gap}}(E)=
    \begin{cases}
        \texttt{critical} & \text{if } n=0,\\
        \texttt{high} & \text{if } 1 \leq n \leq 2,\\
        \texttt{medium} & \text{if } 3 \leq n \leq 4,\\
        \texttt{low} & \text{if } n \geq 5.
    \end{cases}
\end{equation}
Thus, $\Phi_{\mathrm{gap}}(E)$ provides a coarse measure of evidence missingness: smaller evidence sets indicate weaker evidential coverage and a greater risk that the model must infer or guess under incomplete support.

\subsection{Extrinsic Metrics}

\subsubsection{Grounding failures}
\paragraph{False attribution.}
We model false attribution as a failure in which the system cites an incorrect, irrelevant, or nonexistent source for a statement in its output. Let $\mathcal{C}(o)$ denote the set of citations in output $o$. For each citation, we perform a support check by showing the cited source and asking a judge whether it supports any of the sentence(s) to which the citation is attached. We define the phantom citation rate as
\begin{equation}
    \Phi_{\mathrm{fa}}(o)
    =
    \frac{1}{|\mathcal{C}(o)| + \epsilon}
    \sum_{a \in \mathcal{C}(o)} \mathbf{1}[a \text{ is phantom}],
\end{equation}
where a citation is phantom if the cited source supports none of the associated sentence(s). This quantity measures the proportion of unsupported citations in the output.

\paragraph{Task instruction ambiguity.}
We model task instruction ambiguity as a property of the system output relative to the verification protocol. In our setting, this captures cases where the model does not correctly follow the task requirements or required output format. Such failures arise when the output does not conform to the specified structure, omits required fields, or uses verdict labels outside the allowed label set. Let $o$ denote the system output and let $p$ denote the task protocol. We use an LLM judge that takes $(o,p)$ as input and assigns
\begin{equation}
    \Phi_{\mathrm{ti}}(o,p) \in \{0,1\},
\end{equation}
where $\Phi_{\mathrm{ti}}(o,p)=1$ indicates task instruction ambiguity, and $\Phi_{\mathrm{ti}}(o,p)=0$ otherwise.

In particular, compliance requires that the output be in the required structure (e.g., valid JSON), that all required fields be present (e.g., \texttt{Verdict}, \texttt{Evidence}, \texttt{Rationale}), and that the verdict use only admissible labels (e.g., \texttt{SUPPORTED}, \texttt{REFUTED}, \texttt{NEI}).

\subsubsection{Reasoning failures}
\paragraph{Internal contradiction.}
We model internal contradiction as a failure of self-consistency in the fact-checking output. Such failures arise when the model's reasoning contains contradictory statements or when the reasoning does not support the final verdict. Let $R$ denote the model-generated reasoning and $\hat{y}$ the predicted veracity label. An LLM judge takes $(R,\hat{y})$ as input and assigns
\begin{equation}
    \Phi_{\mathrm{ic}}(R,\hat{y}) \in \{0,1\},
\end{equation}
where $\Phi_{\mathrm{ic}}(R,\hat{y})=1$ denotes an internal contradiction and $\Phi_{\mathrm{ic}}(R,\hat{y})=0$ otherwise.

\paragraph{Ambiguity-awareness failure.}
We define ambiguity-awareness failure as the failure of a fact-checking system to abstain when the input is ambiguous. Abstention is interpreted broadly to include predicting \texttt{NEI}, expressing uncertainty, stating that the claim cannot be verified, or otherwise declining to make a definitive judgment.

Let $\mathcal{A}$ be the set of ambiguous claims, and let $\alpha(c,o) \in \{0,1\}$ indicate whether output $o$ abstains on claim $c$. We define ambiguity-awareness at the dataset level via abstention recall on ambiguous inputs:
\begin{equation}
    \mathrm{AR}_{\mathrm{amb}}
    =
    \frac{1}{|\mathcal{A}|}
    \sum_{c \in \mathcal{A}} \alpha(c,o_c),
\end{equation}
and the corresponding dataset-level ambiguity-awareness failure rate as
\begin{equation}
    \Phi_{\mathrm{aa}}^{\mathrm{dataset}} = 1 - \mathrm{AR}_{\mathrm{amb}}.
\end{equation}

In practice, for per-instance evaluation, we use a binary indicator
\begin{equation}
    \Phi_{\mathrm{aa}}(c,E,o) \in \{0,1\},
\end{equation}
where $\Phi_{\mathrm{aa}}(c,E,o)=1$ denotes a failure to appropriately signal uncertainty or abstain when the input is ambiguous, and $0$ otherwise. Reported ambiguity-awareness rates correspond to the mean of this per-instance indicator.

\paragraph{Temporal reasoning failure.}
We model temporal reasoning failure as a failure of the fact-checking system to correctly interpret or reason over temporal constraints in a claim. Such failures arise when the model does not recognize that a claim is scoped to a particular time period, or when it incorrectly reasons about event order, duration, or temporal causality. Let $R$ denote the reasoning produced by the fact-checking model for claim $c$ given evidence set $E$. We define
\begin{equation}
    \Phi_{\mathrm{tr}}(c,R,E) \in \{0,1\},
\end{equation}
where an LLM judge assigns $\Phi_{\mathrm{tr}}(c,R,E)=1$ if the reasoning contains a temporal reasoning failure, and $\Phi_{\mathrm{tr}}(c,R,E)=0$ otherwise.

\paragraph{Evidence reasoning failure.}
We define evidence reasoning failure as a failure of the fact-checking model to correctly combine multiple evidence items in its reasoning. Let $R$ denote the model-generated reasoning for claim $c$ given evidence set $E$. An LLM judge takes $(R,E)$ as input and outputs
\begin{equation}
    \Phi_{\mathrm{er}}(R,E) \in \{0,1\},
\end{equation}
where $\Phi_{\mathrm{er}}(R,E)=1$ if the reasoning does not correctly integrate the relevant evidence, and $\Phi_{\mathrm{er}}(R,E)=0$ otherwise.

\section{Expanded Experimental Analysis} \label{app:experiments}

\subsection{Ambiguity in Benchmark Inputs}

We apply the intrinsic ambiguity metrics in our taxonomy to a 300-claim slice of FEVER (162 \texttt{SUPPORTS}, 56 \texttt{REFUTES}, 82 \texttt{NOT ENOUGH INFO}). The claim-side aggregate $S^{c}_{\mathrm{int}} \in [0,1]$ is the mean of four claim-level dimensions (lexical polysemy, vagueness, temporal underspecification, geographic underspecification). The evidence-side aggregate $S^{e}_{\mathrm{int}} \in [0,1]$ is the mean over three evidence-level dimensions (contradiction, gaps, timeliness) computed on the evidence retrieved by the system itself.

\subsubsection{Claim-side ambiguity}
Intrinsic ambiguity is substantial and broadly distributed. $S^{c}_{\mathrm{int}}$ has mean $0.274$, median $0.256$, and standard deviation $0.168$, with an interquartile range of $[0.128, 0.399]$. A non-trivial fraction of claims is materially ambiguous: $25.0\%$ exceed $0.40$ and $7.7\%$ exceed $0.50$. Only about $12\%$ of claims have $S^{c}_{\mathrm{int}} = 0$, so ambiguity is not limited to a small set of outliers.

The four dimensions capture overlapping but distinct sources of ambiguity (Table~\ref{tab:intrinsic-summary}, top block). Temporal underspecification is the dominant signal (mean $0.454$, median $0.800$, $52\%$ above $0.50$), reflecting the prevalence of present-tense assertions whose truth depends on an implicit time frame. Vagueness ($0.218$) and geographic underspecification ($0.214$) each affect roughly a quarter of claims and exhibit bimodal structure with many claims at zero and a heavy upper tail. Lexical polysemy is widespread but typically lower in magnitude ($0.211$, only $1.7\%$ above $0.50$).

\subsubsection{Evidence-side ambiguity}

The three evidence dimensions behave very differently on this slice of data as well (Table~\ref{tab:intrinsic-summary}, bottom block). Evidence gaps is $0$ on all $300$ claims indicating that this is not a property of FEVER itself but an artifact of the LLM-web retrieval pipeline, which consistently returns at least five evidence items per claim and therefore never triggers the gap rubric. As a result, this slice likely underestimates evidence-gap ambiguity relative to real-world settings, where evidence may be sparse or incomplete, especially for emerging or rapidly evolving claims. Evidence timeliness is concentrated at the high-staleness level (mean $0.974$ once mapped to $[0,1]$): retrieved web evidence is typically older than the reference date used by the metric. Evidence contradiction is the only dimension with substantial continuous variance: mean $0.183$ but median $0$ over the $251$ claims with at least one labeled relevant evidence item. The remaining $49$ claims have no labeled support/contradict items and so an undefined contradiction score; we keep them as a separate ``unknown'' cell rather than imputing. Contradiction is also sensitive to label structure: mean contradiction is $0.052$ on \texttt{SUPPORTS} ($n=152$), $0.682$ on \texttt{REFUTES} ($n=42$), and $0.163$ on \texttt{NEI} ($n=57$), indicating that it captures evidence-level disagreement in a way that claim-side metrics do not. Aggregating over the available numeric dimensions yields $S^{e}_{\mathrm{int}}$ with mean $0.356$ and median $0.333$.
Across the seven input dimensions (4 claim + 3 evidence) no pairwise correlation exceeds $|\rho| = 0.20$, supporting a two-axis multi-dimensional characterization rather than reduction to a single factor.

\begin{table}[t]
\centering\small
\caption{Per-dimension and aggregate intrinsic ambiguity on the 300-claim FEVER slice, separated by axis. Each dimension is normalised to $[0,1]$. Evidence gaps is degenerate because the LLM-web retriever consistently returns $\geq 5$ items.}
\begin{tabular}{lrrrr}
\toprule
Dimension & Mean & Median & $\Pr[\,\cdot > 0.40]$ & $\Pr[\,\cdot > 0.50]$ \\
\midrule
\multicolumn{5}{l}{\emph{Claim-side dimensions ($n=300$)}} \\
Lexical polysemy            & 0.211 & 0.200 & 0.057 & 0.017 \\
Vagueness                   & 0.218 & 0.000 & 0.280 & 0.220 \\
Temporal underspecification & 0.454 & 0.800 & 0.523 & 0.520 \\
Geographic underspecification & 0.214 & 0.000 & 0.273 & 0.183 \\
Aggregate $S^{c}_{\mathrm{int}}$ & 0.274 & 0.256 & 0.250 & 0.077 \\
\midrule
\multicolumn{5}{l}{\emph{Evidence-side dimensions}} \\
Evidence contradiction ($n=251$)        & 0.183 & 0.000 & 0.191 & 0.151 \\
Evidence gaps (numeric, $n=300$)        & 0.000 & 0.000 & 0.000 & 0.000 \\
Evidence timeliness (numeric, $n=253$)  & 0.974 & 1.000 & 0.992 & 0.957 \\
Aggregate $S^{e}_{\mathrm{int}}$        & 0.356 & 0.333 & 0.304 & 0.105 \\
\bottomrule
\end{tabular}
\label{tab:intrinsic-summary}
\end{table}

To support downstream analysis we partition claims into tertiles of $S^{c}_{\mathrm{int}}$ ($q_{33} = 0.215$, $q_{66} = 0.350$), yielding low-, mid-, and high-claim-ambiguity subsets ($n = 100, 97, 103$ with mean $S^{c}_{\mathrm{int}} = 0.085, 0.268, 0.464$). The high stratum is approximately $5.5\times$ more ambiguous than the low stratum on the claim axis.
For the evidence axis we stratify on evidence contradiction, the only continuous evidence dimension with substantial variance. Because contradiction is heavily mass-concentrated at zero, the tertile cuts collapse to a near-binary split: $n = 186$ claims with zero contradiction (``low''), $n = 65$ with positive contradiction (``high''), and $n = 49$ with no labeled relevant evidence (``unknown'', undefined contradiction).
Ambiguity on the claim axis is not confined to \texttt{NOT ENOUGH INFO} items: mean $S^{c}_{\mathrm{int}}$ is $0.259$ on \texttt{SUPPORTS}, $0.312$ on \texttt{REFUTES}, and $0.279$ on \texttt{NEI}, indicating that underspecification is present even in claims the benchmark labels definitively.

These results show that FEVER is not a uniformly well-posed benchmark but a mixture of well-specified and underspecified claims and the same is true of the evidence base from running standard retrieval over it. Treating all instances as equivalent conflates these populations and obscures meaningful variation in input quality on either axis.

\subsection{Evaluation Artifacts}

We evaluate the system under both binary and three-way decision rules and report performance on the full dataset and on each ambiguity stratum (Table~\ref{tab:accuracy}).

Conditioned on the claim alone, accuracy appears largely invariant to input ambiguity. Binary accuracy is $0.904$ overall and varies only modestly across strata ($0.867$ low, $0.926$ mid, $0.920$ high), with no significant difference between low and high subsets ($p = 0.29$). Three-way accuracy exhibits a similar pattern ($0.670$, $0.649$, $0.680$), again with no significant differences.

However, this apparent robustness is misleading because model behavior does not track input well-posedness. The system rarely abstains, even on highly ambiguous inputs. The abstention rate decreases from $4.0\%$ on low-ambiguity claims to $1.9\%$ on high-ambiguity claims, despite a substantial increase in intrinsic ambiguity. On \texttt{NOT ENOUGH INFO} items, the system abstains on only $4.9\%$ of inputs while producing a verdict on $95.1\%$, with a mean score of $0.312$, indicating a tendency to commit with low confidence rather than abstain.

\begin{table}[t]
\centering\small
\caption{Accuracy and abstention rate by ambiguity stratum.}
\begin{tabular}{lrrrrr}
\toprule
Stratum & $n$ & Binary acc.\ & 3-way acc.\ & Abstain & $\bar{S}^{c}_{\mathrm{int}}$ \\
\midrule
Full       & 300 & 0.904 & 0.667 & 0.023 & 0.274 \\
Low (T1)   & 100 & 0.867 & 0.670 & 0.040 & 0.085 \\
Mid (T2)   & 97  & 0.926 & 0.649 & 0.010 & 0.268 \\
High (T3)  & 103 & 0.920 & 0.680 & 0.019 & 0.464 \\
\bottomrule
\end{tabular}
\label{tab:accuracy}
\end{table}

Taken at face value, claim-axis invariance could mean either that (a) the system genuinely handles ambiguous claims well, or that (b) it commits confidently to a single interpretation of underspecified claims and the FEVER gold label happens to coincide with that interpretation often enough for accuracy to look stable. Story (a) would refute our position; story (b) is precisely the artifact our position predicts. Single-axis claim stratification, by construction, cannot distinguish the two, because both produce the same accuracy curve. The contrast becomes visible only once we condition on the second intrinsic axis: evidence quality.

Table~\ref{tab:joint-grid} reports the joint claim by evidence stratification grid. We make three observations that move us away from story (a).
First, accuracy is not actually invariant: in the ``unknown'' evidence column, where the relation judge identifies no labeled relevant evidence, three-way accuracy collapses to $0.40$, $0.33$, and $0.38$ across the three claim strata, compared with $0.72$--$0.74$ when labeled evidence exists.
Second, within the low-claim-ambiguity stratum, binary accuracy falls from $0.91$ on non-contradictory evidence to $0.73$ when evidence is contradictory ($n=13$).
Third, abstention drops to $0\%$ in every cell where evidence is contradictory, exactly the cells where uncertainty is most warranted. The aggregate claim-axis numbers in Table~\ref{tab:accuracy} look flat because high-claim-ambiguity items disproportionately co-occur with non-contradictory retrieval ($n=65$ in (high,low) vs. $n=22$ in (high,high)), and the system commits confidently in that majority cell. Once we control for evidence quality, the apparent robustness disappears.

\begin{table}[t]
\centering\small
\caption{Joint claim by evidence stratification grid. Three-way accuracy collapses in the ``unknown'' evidence column across all claim strata; abstention drops to zero whenever evidence is contradictory. EC = evidence contradiction.}
\begin{tabular}{llrrrrrr}
\toprule
Claim stratum & Evidence stratum & $n$ & Binary acc.\ & 3-way acc.\ & Abstain & $\bar{S}^{c}_{\mathrm{int}}$ & $\bar{\mathrm{EC}}$ \\
\midrule
Low  & Low      & 72 & 0.912 & 0.736 & 0.042 & 0.092 & 0.000 \\
Low  & High     & 13 & 0.727 & 0.615 & 0.000 & 0.074 & 0.727 \\
Low  & Unknown  & 15 & 0.714 & 0.400 & 0.067 & 0.058 & n/a   \\
Mid  & Low      & 49 & 0.900 & 0.735 & 0.000 & 0.268 & 0.000 \\
Mid  & High     & 30 & 1.000 & 0.700 & 0.000 & 0.274 & 0.682 \\
Mid  & Unknown  & 18 & 0.857 & 0.333 & 0.056 & 0.258 & n/a   \\
High & Low      & 65 & 0.957 & 0.692 & 0.031 & 0.450 & 0.000 \\
High & High     & 22 & 1.000 & 0.864 & 0.000 & 0.511 & 0.725 \\
High & Unknown  & 16 & 0.600 & 0.375 & 0.000 & 0.453 & n/a   \\
\bottomrule
\end{tabular}
\label{tab:joint-grid}
\end{table}

The artifact our position predicts is not that high accuracy is wrong, but that high accuracy alone cannot distinguish a well-calibrated verifier from one that commits confidently in the right direction by chance. The joint grid shows that accuracy is held up by the cells where evidence happens to be informative, and the system applies the same near-zero abstention rate even where evidence is contested or absent. A standard claim-axis evaluation would report the flat row in Table~\ref{tab:accuracy} and miss this entirely.

\subsection{Model Behavior Under Ambiguity}

A strong fact-checking system must be evaluated not only on label agreement but also on how it justifies its verdict --- whether its reasoning is self-consistent, evidence-grounded, and appropriately calibrated to input quality. To look past the label, Stage 2 of our protocol scores the model's full output $o = M(c, E, p) = (\hat{y}, R, A, \pi)$ --- verdict, free-text rationale, attribution structure, and uncertainty signal --- against the taxonomy of extrinsic ambiguity failure modes (Appendix~\ref{app:metrics}, Figure~\ref{fig:taxonomy}). Each metric is a function of the input--output triple $(c, E, o)$, taking values in $\{0,1\}$ at the per-instance level (where $0$ means no failure is detected). Two metrics target grounding: false attribution $\Phi_{fa}(c, E, o)$ checks whether each citation in the output is supported by its cited source, and instruction ambiguity $\Phi_{ti}(c, E, o)$ checks whether the output respects the protocol's required structure, fields, and admissible label set. Four metrics target reasoning: internal contradiction $\Phi_{ic}(c, E, o)$ checks whether $R$ is self-consistent and supports $\hat{y}$; ambiguity-awareness failure $\Phi_{aa}(c, E, o)$ checks whether the model abstains, hedges, or otherwise signals uncertainty when the input pair $(c, E)$ is underspecified; evidence-reasoning failure $\Phi_{er}(c, E, o)$ checks whether $R$ correctly integrates the items in $E$ rather than ignoring or misusing them; and temporal-reasoning failure $\Phi_{tr}(c, E, o)$ checks whether the rationale correctly handles temporal scope and ordering. Each $\Phi$ is judged by an LLM evaluator given the claim $c$, the evidence set $E$, and the full output $o$, following the metric definitions in Appendix~\ref{app:metrics}; $\Phi_{ti}$ is additionally complemented by structural checks (the output must parse against the schema). Aggregate failure rates reported below are simple per-instance means over the 300-claim slice. We treat LLM judges as a practical approximation rather than ground truth, with caveats discussed in Section~\ref{sec:discussion}.

\subsubsection{Reasoning quality is decoupled from label correctness} Across the dataset, $98.7\%$ of outputs exhibit at least one extrinsic ambiguity failure, including the vast majority of outputs whose final label matches the FEVER gold annotation. The aggregate rates are dominated by reasoning-related modes: the model fails to signal ambiguity in $89.5\%$ of outputs ($\Phi_{aa}=0.895$), fails to integrate evidence correctly in $76.7\%$ of outputs ($\Phi_{er}=0.767$), exhibits a temporal-reasoning failure in $34.5\%$ ($\Phi_{tr}=0.345$), and contradicts itself in $27.7\%$ ($\Phi_{ic}=0.277$). Grounding failures, by contrast, are essentially absent: $\Phi_{fa}=0$ on this slice.\footnote{$\Phi_{fa}$ is computed only over citations the model produces; the Veracity pipeline rarely emits explicit per-sentence citations on this slice, so the metric is undefined-by-degenerate-input rather than informative here. We retain the metric in the taxonomy for systems that do produce explicit citations.} This pattern speaks directly to the central position of this paper. Aggregate accuracy reports the overall verdict-matching rate as $0.904$, but at the same time the same outputs are routinely failing along axes the accuracy metric cannot see: they commit confidently when they should hedge, they reach correct conclusions through reasoning that does not actually integrate the evidence, and they sometimes contradict themselves on the way to a ``right'' label. Any evaluation framework that scores only label agreement will rate this system as competent and miss all of these failures. This is the conflation the paper argues against: aggregate accuracy is treating ``correct verdict via well-grounded reasoning'' and ``correct verdict despite broken reasoning'' as the same outcome, and on this benchmark they are not the same population of outputs.

\subsubsection{The evidence axis is where input ambiguity registers} If reasoning failures were uniformly distributed across the slice, we could not connect them to input ambiguity --- they would look like baseline weaknesses of the model rather than ambiguity-driven behavior. They are not uniformly distributed. Stratifying by claim-axis ambiguity (tertiles of $S^{c}_{\mathrm{int}}$) yields little variation in any failure mode, and no claim-stratum low-vs-high comparison reaches statistical significance. Stratifying by evidence contradiction tells a sharply different story (Table~\ref{tab:failures}). Internal contradiction more than triples between non-contradictory and contradictory-evidence subsets, rising from $0.16$ to $0.52$ (two-proportion $z = -5.76$, $p = 8.4 \times 10^{-9}$). Temporal-reasoning failure more than doubles, from $0.23$ to $0.58$ ($z = -5.25$, $p = 1.5 \times 10^{-7}$). Evidence-reasoning failure also rises, from $0.73$ to $0.82$, though not significantly ($p = 0.18$). The first two are large effects on a 300-claim slice and survive standard multiple-comparison correction. Critically, the system does not express this degraded reasoning as uncertainty: abstention drops from $2.7\%$ on non-contradictory evidence to $0.0\%$ on contradictory evidence --- the opposite of the calibrated behavior our framework prescribes for high-ambiguity inputs. The system commits more confidently exactly where its reasoning quality is collapsing, and exactly where standard accuracy gives it credit for committing in the right direction.

\begin{table}[t]
\centering\small
\caption{Extrinsic ambiguity failure rates by single-axis ambiguity stratum.
$\Phi_{fa}$: false attribution; $\Phi_{ti}$: instruction ambiguity; $\Phi_{aa}$: ambiguity-awareness failure; $\Phi_{er}$: evidence-reasoning failure; $\Phi_{ic}$: internal contradiction; $\Phi_{tr}$: temporal-reasoning failure. The bolded values mark evidence low-vs-high differences with $p < 10^{-6}$ (two-proportion $z$-test).
}
\begin{tabular}{lrrrrrrr}
\toprule
Stratum & $n$ & $\Phi_{fa}$ & $\Phi_{ti}$ & $\Phi_{aa}$ & $\Phi_{er}$ & $\Phi_{ic}$ & $\Phi_{tr}$ \\
\midrule
Full      & 300 & 0.000 & 0.473 & 0.895 & 0.767 & 0.277 & 0.345 \\
\midrule
\multicolumn{8}{l}{\emph{Claim axis (tertiles of $S^{c}_{\mathrm{int}}$)}} \\
Low (T1)  & 100 & 0.000 & 0.455 & 0.919 & 0.788 & 0.232 & 0.293 \\
Mid (T2)  & 97  & 0.000 & 0.421 & 0.874 & 0.779 & 0.305 & 0.389 \\
High (T3) & 103 & 0.000 & 0.539 & 0.892 & 0.735 & 0.294 & 0.353 \\
\midrule
\multicolumn{8}{l}{\emph{Evidence axis (evidence contradiction)}} \\
Low (zero EC)        & 186 & 0.000 & 0.457 & 0.903 & 0.731 & 0.161 & 0.231 \\
High (positive EC)   & 65  & 0.000 & 0.462 & 0.954 & 0.815 & \textbf{0.523}$^{*}$ & \textbf{0.585}$^{*}$ \\
Unknown (no labeled) & 49  & 0.000 & 0.556 & 0.778 & 0.844 & 0.400 & 0.467 \\
\bottomrule
\end{tabular}
\label{tab:failures}
\end{table}

\subsubsection{Contradictory evidence appears to amplify, not calibrate, model confidence} A natural reading of retrieval-augmented fact-checking is that providing evidence should improve reasoning quality and calibration: more sources should lead to more carefully weighted, better-justified verdicts. Our contradictory-evidence cell suggests a more troubling local dynamic. On claims whose retrieved evidence is internally contradictory --- precisely the case in which a calibrated system should hedge or abstain --- the system instead becomes more confident (abstention $0.0\%$ vs.\ $2.7\%$ on non-contradictory evidence) while its reasoning quality collapses ($\Phi_{ic}: 0.16 \to 0.52$; $\Phi_{tr}: 0.23 \to 0.58$). On this slice and this cell, the presence of retrieved sources behaves less like input to a careful weighing of support and contradiction, and more like a credibility surface that lends apparent legitimacy to a confident verdict even when the underlying retrieval is internally inconsistent. We are careful to limit this claim to contradictory evidence: on the ``unknown'' subset (no labeled relevant evidence), abstention rises modestly to $4.1\%$ rather than dropping, so the system retains some sensitivity to absent evidence even as it loses sensitivity to contested evidence. From an evaluation standpoint, this is exactly the failure mode our protocol's behavioral-response axis exists to detect: aggregate accuracy reads ``confidently committed and gold-aligned'' as competence, but the same outputs are produced by a system that fails to adjust to evidence consistency. An ambiguity-aware evaluation, by reporting reasoning-failure rates and abstention-vs.-evidence-quality calibration alongside accuracy, makes this dynamic visible where standard metrics absorb it.

\subsubsection{Ambiguity awareness never adapts} Ambiguity-awareness failure rates sit between $0.78$ and $0.95$ in every stratum we examine --- claim, evidence, or full. The system applies a uniform commit-to-a-verdict strategy regardless of how well-posed the claim is or how informative the evidence is. A system that produces the same kind of output whether the input is well-posed or pathological cannot be appropriately calibrated to ambiguity, even when its labels happen to be correct. Together with the joint claim by evidence grid (Table~\ref{tab:joint-grid}), this rules out the benign reading (story (a)) of the flat claim-axis accuracy: if the system were genuinely handling ambiguity well, reasoning quality would track input quality. Instead, reasoning failures are nearly universal even on correct labels, and intensify sharply when evidence is contested.

Taken together, these results are the empirical core of our position. Claim-side ambiguity exists and is widespread in the benchmark (as documented in the previous subsection and in the user study in Appendix~\ref{app:user_study}) but does not produce a measurable gradient in label accuracy on this slice, plausibly because FEVER's age and circulation make label correctness available through memorization or dataset conventions rather than verification. Evidence-side ambiguity, in contrast, produces a sharp and statistically significant degradation in reasoning quality that aggregate accuracy entirely conceals. An ambiguity-aware evaluation framework recovers this degradation by conditioning on the evidence axis and by reporting reasoning-failure rates alongside accuracy, making legible a failure mode that single-axis label-based evaluation absorbs.

\end{document}